\documentclass{article}

\PassOptionsToPackage{numbers, compress}{natbib}

\usepackage[main, final]{neurips_2026}

\usepackage[utf8]{inputenc}
\usepackage[T1]{fontenc}
\usepackage{hyperref}
\usepackage{url}
\usepackage{booktabs}
\usepackage{amsfonts}
\usepackage{nicefrac}
\usepackage{microtype}
\usepackage{xcolor}

\usepackage{pifont}
\newcommand{\cmark}{\ding{51}}
\newcommand{\xmark}{\ding{55}}
\usepackage{graphicx}
\usepackage{duckuments}
\usepackage{multicol}
\usepackage{multirow}
\usepackage{booktabs}
\usepackage{tcolorbox}
\usepackage{amsmath} 
\usepackage[table]{xcolor}
\usepackage{ulem} 
\usepackage{makecell} 
\usepackage{array}
\newcolumntype{C}[1]{>{\centering\arraybackslash}p{#1}}

\definecolor{rowgray}{gray}{0.96}
\definecolor{bestcolor}{HTML}{1F77B4}
\definecolor{secondcolor}{HTML}{AEC7E8}

\newtcolorbox{conclusionbox}{
  colback=gray!10!white,
  colframe=gray!50!black,
  arc=5pt,
  boxrule=1pt,
  left=5pt, right=5pt, top=5pt, bottom=5pt,
  fontupper=\bfseries\small
}
\usepackage{listings}

\usepackage[titletoc, title]{appendix}
\usepackage{titletoc}

\title{Despa: Resolving Spatial Collapse in VLMs via Depth-Grounded Geometry}

\author{
Yujing Lou\textsuperscript{1,2}, 
Pingyi Chen\textsuperscript{2,3}, 
Shen Cao\textsuperscript{2},
Lubin Fan\textsuperscript{2,$\dagger$}, \\
\textbf{Yue Wu\textsuperscript{2}, 
Lizhuang Ma\textsuperscript{1}, 
Jieping Ye\textsuperscript{2}} \\ 
\textsuperscript{1}Shanghai Jiao Tong University \quad \textsuperscript{2}Alibaba Token Hub, Alibaba Group \\
\textsuperscript{3}Zhejiang University
}

\begin{document}

\maketitle
{\renewcommand{\thefootnote}{\ensuremath{\dagger}}\footnotetext{Corresponding author.}}

\begin{abstract}
    Vision-Language Models (VLMs) excel at open-world 2D perception but struggle with precise metric spatial reasoning, a key requirement for applications like autonomous driving, navigation, and embodied intelligence. We identify this as a structural limitation: images are 2D projections of the 3D world, inherently suffering from projective ambiguity, while VLM components favor semantic understanding and rely on 2D positional bias, leading to Spatial Collapse. To address this, we propose \textbf{Despa}, a \textbf{De}pth-grounded \textbf{spa}tial VLMs that injects depth-based geometric information via Geometric Positional Embedding (GPE) and Depth-aware Rotational Positional Embedding (DoPE). To expose masked limitations in current benchmarks, we construct SpaDataset (1.7M QA pairs) and SpaBench (2,051 QAs), to our knowledge the largest fine-grained training corpus and benchmark suite for metric spatial reasoning. They cover three difficulty levels and ten sub-tasks across diverse settings.  
    The fine-tuned Despa-4B model consistently outperforms general-purpose, closed-source, and specialized VLMs on SpaBench by 27.9\% over Qwen3-VL-235B-A22B and 31.1\% over GPT-5.2, generalizes to MSMU (66.3\%), RefSpatial-U (42.4\%), and the multi-frame VSI-Bench (66.0\%), and consistently lifts LLaVA-1.5, Qwen2.5-VL, and Qwen3-VL backbones, achieving the performance with only a 4B model.

\end{abstract}

\section{Introduction}
\label{sec:intro}

Vision-Language Models (VLMs) have advanced rapidly in open-world 2D perception and language grounding~\cite{yang2023dawn,hurst2024gpt4o,team2023gemini,liu2023visual,liu2023improvedllava,li2024llava,qwenvl,bai2025qwen2,zhu2025internvl3,team2025gemma}, and their capabilities are evolving from 2D image understanding toward 3D spatial intelligence. When applied to tasks that demand metric quantities, e.g., judging whether a robotic arm can reach a target, whether a vehicle can pass through a narrow passage, or estimating relative distances during navigation, a natural question arises: \textit{how far are current VLMs from precise metric spatial reasoning?} Recent evaluations consistently show that even the most advanced VLMs fall short on such tasks~\cite{kamath2023whatsup,spatialvlm,cai2024spatialbot,daxberger2025mm}. A common hypothesis is that scaling visual-instruction data will eventually close this gap. We argue, however, that the deficit is not primarily a data problem: it is rooted in a structural Spatial Collapse of standard VLM architectures, in which both ingredients through which geometry can enter self-attention are 2D in nature.

To achieve precise metric spatial reasoning, VLMs should capture accurate geometries from the inputs. However, the input images/videos themselves does not provide an explicit 3D coordinate system. Instead, current VLM architectures prioritize semantic invariance over geometric fidelity. Specifically, a self-attention block captures geometry from visual context through exactly two ingredients: the visual token features and the rotary position embeddings that modulate their inner products. In current general VLMs both are 2D, which decomposes spatial collapse into two facets.
(1) Token-side collapse. Standard vision encoders such as CLIP and SigLIP are trained for semantic alignment under explicit scale and translation invariance~\cite{radford2021learning,zhai2023sigmoid}, so visual tokens preserve strong semantics while compressing and entangling metric quantities such as absolute scale and exact depth. The issue compounds in the multi-frame case: the same physical point seen from two viewpoints projects to different patches with no shared geometric anchors to align them consistently. 
(2) Position-side collapse. Vanilla RoPE is designed to distinguish sequential positional shifts. Multimodal RoPE allocates every channel to one of time-height-width $(t, h, w)$, so the relative phase between two visual tokens depends on $(\Delta t, \Delta h, \Delta w)$ alone. Two patches that sit at nearly the same image position but on opposite sides of an occlusion boundary, with arbitrarily large depth gap $\Delta z$, are still treated as one neighborhood by self-attention. Distinguishing them requires depth as a third axis that the rotary spectrum can actually read.

Rather than forcing VLMs to implicitly rediscover depth from 2D supervision, we propose Despa, a depth-grounded extension of standard VLMs that re-enters metric 3D geometry at exactly these two loci, with minimal disturbance to the rest of the pretrained backbone:
(1) Geometric Positional Embedding (GPE) attaches a metric anchor to every visual token and fuses it into the token features at the multimodal interface. The anchor is the per-patch depth in the single-image case (Depth Positional Embedding, DPE) and the per-pixel world coordinate, jointly estimated over the entire clip, in the video case (World-Coord Positional Embedding, WPE), so multi-view consistency is enforced at the input rather than left to attention to recover.
(2) Depth-aware Rotational Positional Embedding (DoPE) integrates depth into the rotary positional encoding that self-attention uses, so the relative phase between two visual tokens reflects their 3D offset including the depth gap, restoring the model's ability to discriminate tokens that lie close in the image plane but far apart in depth. In practice we realize this with a lightweight channel reallocation that overwrites only a small subset of low-frequency RoPE channels with depth, so that the pretrained $(t,h,w)$ priors are kept largely intact.

Spatial collapse exists especially on tasks that strictly require metric quantities. Existing spatial benchmarks are dominated by qualitative questions, e.g., ``above/below'', that strong semantic priors can answer without geometric grounding, which masks the underlying deficit. To expose and stress-test metric reasoning, we construct SpaBench, a benchmark of 2{,}051 evaluation questions spanning three difficulty levels and ten fine-grained metric sub-tasks, grouped into Fundamental Metric Perception, Relational Metric Reasoning, and Interactive Metric Inference. Its companion training corpus SpaDataset provides 1.7M QA pairs derived from nearly 5M physical metric annotations across indoor, outdoor, synthetic, and real-world scenes, simultaneously achieving large scale and high metric density.

Extensive experiments validate Despa. Fine-tuned on SpaDataset, Despa-4B reaches $61.8\%$ on SpaBench, outperforming the open-source Qwen3-VL-235B-A22B\cite{bai2025qwen3vltechnicalreport} by $27.9$ points, the closed-source GPT-5.2\cite{gpt4} by $31.1$ points, and the spatial specialist SenseNova-SI-1.1\cite{sensenova-si} by $36.0$ points, with the largest gains on depth-sensitive tasks (Route, Point Distance, Point Depth) where every other baseline collapses. Trained on the corresponding splits, Despa-4B further reaches $66.3\%$ on MSMU\cite{chen2025sdvlm}, $42.4\%$ on RefSpatial-U\cite{zhou2025roborefer}, and $66.0\%$ on the multi-frame VSI-Bench\cite{yang2024vsibench}, beating domain specialists (SD-VLM, RoboRefer, Cambrian-S) and 235B-class generalists, and consistently lifts LLaVA-1.5 (1D RoPE)\cite{liu2023improvedllava}, Qwen2.5-VL (chunked M-RoPE)\cite{bai2025qwen2}, and Qwen3-VL (interleaved M-RoPE)\cite{bai2025qwen3vltechnicalreport} backbones on SpaBench, confirming that depth grounding at both loci is a generalizable solution rather than a backbone-specific trick. Our contributions are summarized as follows:
\begin{itemize}
    \item We identify Spatial Collapse as the structural cause of metric reasoning failures in current VLMs, and decompose it into token-side collapse  and position-side collapse.
    \item We propose Despa, an extension of standard VLMs that injects metric 3D geometry through Geometric Positional Embedding (GPE) and Depth-aware Rotational Positional Embedding (DoPE), making self-attention 3D-aware with minimal disturbance to the pretrained priors.
    \item We construct SpaDataset and SpaBench, to our knowledge the largest and most metric-dense training corpus and benchmark suite for fine-grained metric spatial reasoning, designed to expose deficits that qualitative benchmarks hide.
    \item Across multiple benchmarks and three RoPE families, Despa consistently surpasses general-purpose, closed-source, and spatial-specialist baselines, achieving state-of-the-art performance with a 4B backbone.
\end{itemize}

\section{Related Work}

\textbf{Spatial VLMs.} Despite significant progress in visual reasoning, VLMs are fundamentally constrained in 3D spatial cognition. To bridge this gap, a prominent line of research has explored direct 3D representations by integrating point cloud encoders with large language models \cite{3dllm,chen2024ll3da,huang2024leo,scenellm,sun2025layoutvlm,SpatialLM}. Another paradigm leverages video sequences as the primary input modality to acquire spatial understanding through temporal correspondence and multi-view geometry \cite{yang2024vsibench,zheng2024video3dllm,wu2025spatialmllm,zhou2025vlm4d}. Complementary to complex modalities, an emerging paradigm focuses on depth-enhanced 2D perception. 
They treat depth maps as additional visual inputs to strengthen their vision embeddings \cite{cheng2024spatialrgpt,cai2024spatialbot,liu2025ssr,chen2025sdvlm}. Recent works demonstrate that spatial intelligence can be substantially scaled through systematic data curation and multi-task fine-tuning \cite{yang2025cambrians,tencent2026hyembodied05,sensenova-si}. 

\textbf{Positional Encoding Architectures.} 
Vanilla RoPE \cite{su2021roformer} processes multi-modal inputs as 1D sequences. Multimodal RoPE (M-RoPE) \cite{bai2025qwen2,bai2025qwen3vltechnicalreport,huang2025revisiting} extends rotary embedding into temporal, height, and width dimensions, yet fusing the temporal axis into high-frequency channels impairs long-range dependencies. Subsequent work addresses this via frequency reallocation, VideoRoPE \cite{wei2025videorope} with low-frequency temporal allocation, VRoPE \cite{liu2025vrope} with balanced spatio-temporal encoding, and long-range modeling such as Hyperbolic RoPE (HoPE) \cite{dai2025hope}. Nevertheless, these methods still lack genuine 3D spatial awareness. LieRE \cite{ostmeier2025liere} generalizes RoPE to n-dimensional inputs via Lie group rotations, yet depth remains implicitly obscured in planar projections. Depth Positional Encoding (DPE) \cite{chen2025sdvlm} is therefore proposed to compensate for this geometric loss with explicit depth cues.

\begin{figure*}[t]
    \centering
        \includegraphics[width=\linewidth]{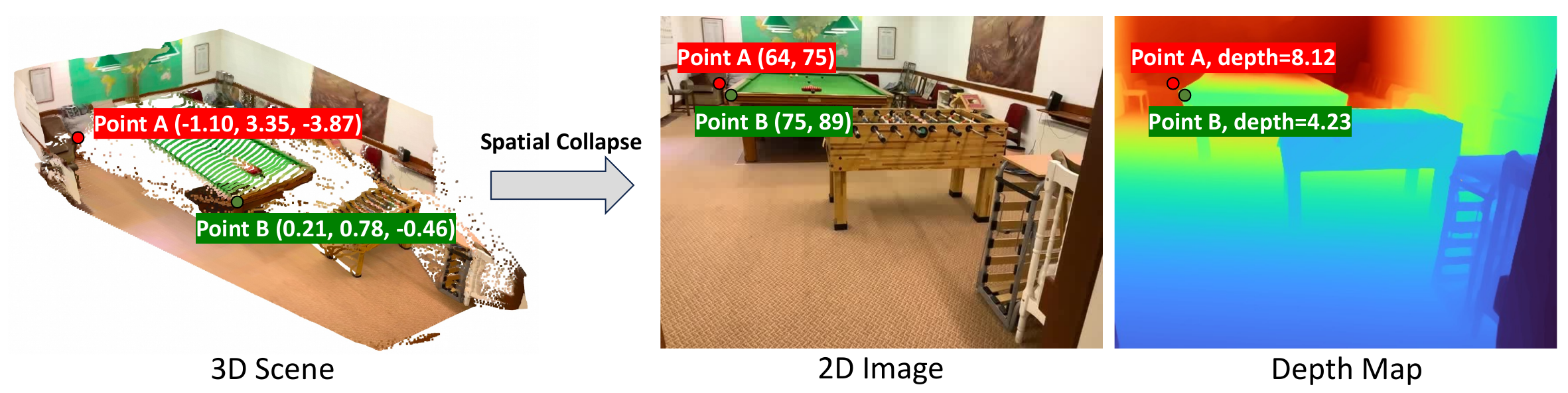}
        \caption{\textbf{Spatial Collapse}. Two adjacent points A and B in an image may have huge 3D spatial positional divergence (e.g., world coordinates and depth).}
    \label{fig:insight}
\end{figure*}
\section{Preliminaries}
\label{sec:preliminaries}

A decoder self-attention block consumes a token sequence $\mathbf{X} = [\mathbf{x}_1, \dots, \mathbf{x}_N]$ formed by concatenating visual and text tokens, and produces queries, keys, and values via
\begin{equation}
\label{eq:attn_master}
    \mathbf{Q} = f_{rope}(\mathbf{W}_Q\, \mathbf{X};\,\mathbf{p}), \quad
    \mathbf{K} = f_{rope}(\mathbf{W}_K\, \mathbf{X};\,\mathbf{p}), \quad
    \mathbf{V} = \mathbf{W}_V\, \mathbf{X},
\end{equation}
which then feed standard scaled dot-product attention. Here $\mathbf{p} = (\mathbf{p}_1, \dots, \mathbf{p}_N)$ collects the RoPE position descriptors. For simplicity, here use 
$f_{rope}(\mathbf{x}_i, p_i)$ as the operation on each token, which is obtained by rotating each pair in a 2D subspace:
\begin{equation}
    f_{rope}(\mathbf{x}_i, p_i) =  \mathbf{R}_{p_i} \mathbf{x}_i,
\end{equation}
where $\mathbf{R}_{p_i} \in \mathbb{R}^{D \times D}$ is a block-diagonal rotation matrix formulated as $\mathbf{R}_{p_i} = \text{diag}(\mathbf{r}_{p_i}^{(0)}, \dots, \mathbf{r}_{p_i}^{(D/2-1)})$. Each $2 \times 2$ block $\mathbf{r}_{p_i}^{(j)}$ corresponds to the $j$-th frequency band:
\begin{equation}
    \mathbf{r}_{p_i}^{(j)} = \begin{pmatrix}
        \cos p_i\theta_j & -\sin p_i\theta_j \\
        \sin p_i\theta_j & \cos p_i\theta_j
    \end{pmatrix},
\end{equation}
where $\theta_j = b^{-2j/D}$ is the rotation frequency.
Eq.~(\ref{eq:attn_master}) thus exposes exactly two loci at which geometry can enter the block: (i) the token features $\mathbf{X}$ that define $\mathbf{Q}, \mathbf{K}, \mathbf{V}$, and (ii) the channel-allocation rule inside $f_{rope}$ that maps each $\mathbf{p}_i$ to per-channel rotation angles.

\paragraph{Visual Tokenization.}
A vision encoder $E_v$ followed by an MLP projector turns image $\mathbf{I}$ into flattened visual tokens $\{\mathbf{v}_i\}_{i=1}^{N_v}$ with $\mathbf{v}_i \in \mathbb{R}^D$, each summarizing a 2D patch on the $h{\times}w$ grid. These are then concatenated with text tokens to form the input sequence $\mathbf{X}$ of Eq.~(\ref{eq:attn_master}).

\paragraph{Self-Attention Discriminates Positions via RoPE.}
Self-attention is permutation-invariant on its own, and the position-awareness of Eq.~(\ref{eq:attn_master}) comes entirely from $f_{rope}$. Given a scalar position $p$ and a projected query/key $\mathbf{x} \in \mathbb{R}^D$, $f_{rope}$ groups $\mathbf{x}$ into $D/2$ pairs and rotates the $j$-th pair by an angle $p\theta_j$ with $\theta_j = b^{-2j/D}$ and $b = 10{,}000$. So query--key inner products depend on their positional difference. Letting $p^{(j)}_i$ denote the scalar position fed to channel $j$ for token $i$, the per-channel relative phase between two tokens at positions $p_m$ and $p_n$ is
$
\Delta\phi_j(p_m, p_n) \;=\; (p^{(j)}_n - p^{(j)}_m)\,\theta_j
$.
Existing positional encodings differ only in the channel-allocation rule that defines $p^{(j)}_i$. Multimodal RoPE (M-RoPE) promotes each visual token's position to a 3-tuple $\mathbf{p}_i = (t_i, h_i, w_i)$ on the temporal--height--width lattice and partitions the channel index set $\mathcal{I} = \{0, \dots, D/2-1\}$ into three disjoint subsets $\mathcal{I} = \mathcal{I}_t \cup \mathcal{I}_h \cup \mathcal{I}_w$, so that
\begin{equation}
\label{eq:mrope_alloc}
    p^{(j)}_i \;=\;
    \begin{cases}
        t_i, & j \in \mathcal{I}_t, \\
        h_i, & j \in \mathcal{I}_h, \\
        w_i, & j \in \mathcal{I}_w,
    \end{cases}
\end{equation}
making $\Delta\phi_j$ between two visual tokens a function of $(\Delta t, \Delta h, \Delta w)$ alone. In practice, chunked M-RoPE~\cite{bai2025qwen2} assigns three contiguous channel chunks to $t/h/w$, while interleaved M-RoPE~\cite{wei2025videorope,lihope,huang2025revisiting,bai2025qwen3vltechnicalreport} alternates the axes across the spectrum so every axis sees both high-/low-frequency channels.

\section{Analysis: Spatial Collapse in General VLMs}
\label{sec:analysis}

Eq.~(\ref{eq:attn_master}) exposes two geometric entry points: the token feature $\mathbf{X}$ and the multimodal positions $\mathbf{p}$. In current VLMs both are 2D in nature. For $i\in\mathcal{V}$ where $\mathcal{V}$ is the index set of visual tokens, $\mathbf{x}_i$ is a flat patch embedding of 2D semantics, and $\mathbf{p}_i = (t_i, h_i, w_i)$ encodes only image-plane and sequential coordinates. 
We refer to this dual absence as \textbf{Spatial Collapse} and dissect it into a token-side and a position-side collapse. 

\noindent\textbf{Token-side Collapse.}
\label{sec:analysis_token}
As shown in Fig.~\ref{fig:insight}, the pinhole projection from a 3D point $(x, y, z)$ to a pixel $(u, v)$ already discards one geometric degree of freedom. Standard vision encoders, e.g., CLIP~\cite{radford2021learning} and SigLIP~\cite{zhai2023sigmoid}, trained for semantic alignment under explicit scale and translation invariance, they produce embeddings $\mathbf{v}_i$ that preserve strong semantics while compressing metric quantities (absolute scale, exact depth). Whenever a scene departs from data priors picked up during spatial QA tuning, the next-token distribution stays semantically sharp but geometrically ambiguous, surfacing as hallucination on precise spatial reasoning. 
The pathology is amplified for multi-frame inputs: the same physical point seen from two viewpoints projects to different patches with different latent geometries, with no shared coordinate to align them across frames.
\textbf{Insight 1: vision tokens are dominated by semantics and their metric geometry is collapsed.}

\noindent\textbf{Position-side Collapse.}
\label{sec:analysis_rope}
Even granting a token feature aware of its 3D position, the geometry of pairwise attention remains effectively planar. Under the M-RoPE allocation of Eq.~(\ref{eq:mrope_alloc}), $\Delta\phi_j$ between two visual tokens is a function of $(\Delta t, \Delta h, \Delta w)$ alone, leaving no channel for an out-of-plane axis such as depth. In Fig.~\ref{fig:insight}, an object-boundary patch and a background patch are adjacent in the image plane (small $\Delta h, \Delta w$) but separated by a large depth gap. M-RoPE encodes them as one neighborhood, and attention is structurally biased to mix them regardless of $\Delta z$. The model is forced to fight its own positional prior, recovering 3D separation purely from semantic context---an objective that is data-hungry and brittle under heavy occlusion or unusual viewpoints.
\textbf{Insight 2: the visual positional manifoldis intrinsically 2D in space, and self-attention is structurally biased regardless of the input tokens' 3D positions.}

\section{Method}
\label{sec:method}

Following the two loci of Eq.~(\ref{eq:attn_master}),  we propose \textbf{Despa}, a \textbf{De}pth-grounded \textbf{spa}tial VLM. Despa is mainly composed of two modifications: (i) Geometric Positional Embedding (GPE), attaches a metric geometric anchor to every visual token and fuses it into the LLM's input visual tokens. (ii) Depth-aware Rotational Positional Embedding (DoPE), make the self-attention depth-aware for distinguishing 3D positional divergence. 

\begin{figure*}[t]
    \centering
        \includegraphics[width=\linewidth]{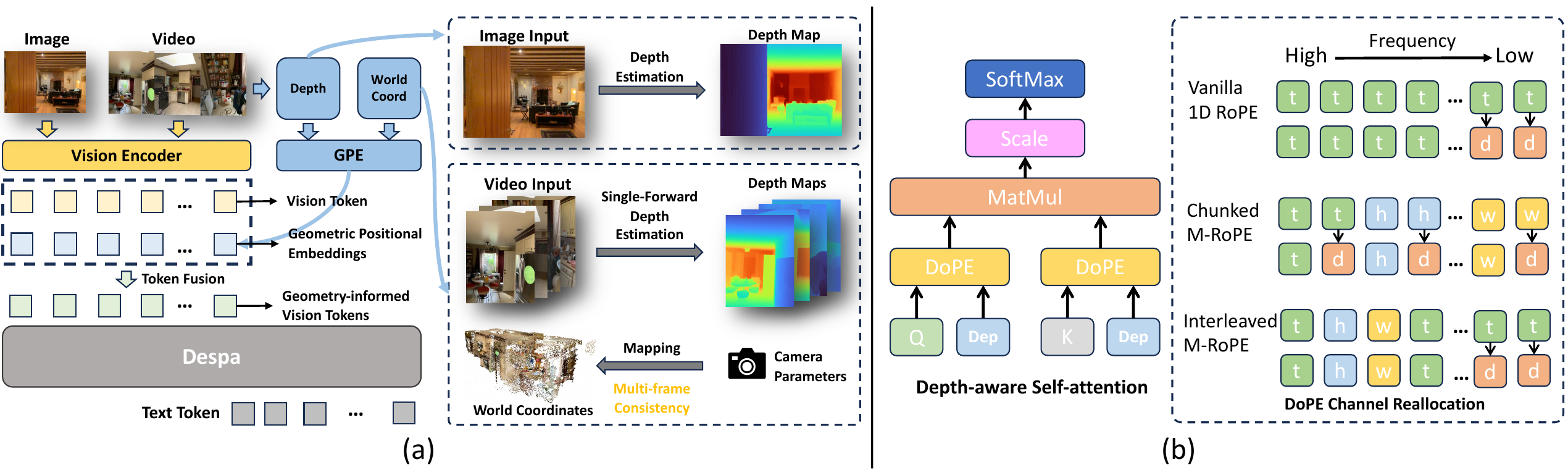}
        \caption{(a) Despa architecture with GPE. (b) Depth-aware self-attention via DoPE and the depth channel reallocation strategies.}
    \label{fig:architecture}
\end{figure*}

\subsection{Complementing Visual Tokens with Geometric Context}
\label{sec:method_gpe}

In this section, we introduce the geometric positional encoding to encode a modality-dependent metric anchor $\mathbf{c}_i$ for each visual token. The anchor captures its physical out-of-plane location. GPE utilizes a parameter-free sinusoidal map $\phi$ for positional encoding and fuse the result into the visual token by a single residual addition at the multimodal interface:
\begin{equation}
\label{eq:gpe_fusion}
    \tilde{\mathbf{v}}_i \;=\; \mathbf{v}_i + \phi(\mathbf{c}_i),
    \qquad
    \phi(\mathbf{c}_i)[2j] = \sin\!\left(\tfrac{c_i^{\alpha(j)}}{b^{2j/D}}\right), \quad
    \phi(\mathbf{c}_i)[2j{+}1] = \cos\!\left(\tfrac{c_i^{\alpha(j)}}{b^{2j/D}}\right),
\end{equation}
for $j = 0, \dots, D/2-1$, with base $b = 10{,}000$ matching the RoPE frequency basis $\theta_j = b^{-2j/D}$. Text tokens are untouched ($\tilde{\mathbf{x}}_i = \mathbf{x}_i$ for $i \notin \mathcal{V}$). Geometries enters the residual stream once at this interface and propagates through subsequent decoder layers. 
The two ingredients of Eq.~(\ref{eq:gpe_fusion}), the dimensionality of $\mathbf{c}_i$ and the axis-binding map $\alpha(j)$, are dictated by the modality.

\noindent\textbf{Depth Positional Embedding (DPE) for Single Images.}
\label{sec:method_dpe}
Given a single image $\mathbf{I}$ and an estimated depth map $\mathbf{Z}$, we align it with the patch grid by adaptive average pooling, take the per-patch scalar $z_i$ as the 1D anchor $\mathbf{c}_i = z_i \in \mathbb{R}$, and bind every channel to that single axis ($\alpha(j) \equiv 0$, with $c_i^0 = z_i$).

\noindent\textbf{World-Coord Positional Embedding (WPE) for Videos.}
\label{sec:method_wpe}
For videos, a per-frame, camera-frame depth is no longer comparable across views, so we lift depth into a frame-shared world frame. To make this lift well defined, a single feed-forward pass of a depth estimation model over the entire clip jointly produces (i) per-frame depths $\{\mathbf{Z}_t\}$ that are consistent across views and (ii) a unified set of intrinsics $\{\mathbf{K}_t\}$ and extrinsics $\{(\mathbf{R}_t, \mathbf{t}_t)\}$ in a common world frame. It avoids the per-frame scale and pose drift of independent monocular estimates. Per-pixel depth is then lifted via pinhole back-projection. For a pixel $(u_i, v_i)$ with depth $z_i$, the world coordinates is 
\begin{equation}
\label{eq:world_lift}
    \mathbf{c}_i^{\text{world}} \;=\; \mathbf{R}_{t_i}\, \pi^{-1}(u_i, v_i, z_i;\, \mathbf{K}_{t_i}) \;+\; \mathbf{t}_{t_i},
\end{equation}
and average-pooled to the patch grid, yielding a per-token 3D anchor $\mathbf{c}_i = (X_i, Y_i, Z_i) \in \mathbb{R}^3$ in metric meters. WPE make multi-frames consistent: along each viewing ray the world coordinate is determined by $z_i$ up to a fixed rigid transform, while identical physical points across frames now share an identical anchor by construction. To encode this 3D anchor through Eq.~(\ref{eq:gpe_fusion}), we share the full frequency spectrum across all three world axes by binding $\alpha(j) = j \bmod 3$ (with $0\!\to\!X$, $1\!\to\!Y$, $2\!\to\!Z$), so every axis sees both high and low-frequency channels in the spirit of interleaved M-RoPE. 

\subsection{Depth-Aware Self-Attention via RoPE Reallocation}
\label{sec:method_dope}
GPE enriches token features with explicit coordinates, but pairwise attention between visual tokens are still 2D. Two adjacent visual tokens  in the image plane but far apart in depth are still treated as one neighborhood by only encoding $(t,h,w)$. To compensate this collapse on the relation side, \textbf{DoPE} (\textbf{D}epth-aware R\textbf{o}tational \textbf{P}ositional \textbf{E}mbedding) extends the position of visual tokens to $(t,h,w,z)$, and picks a subset $\mathcal{I}_z$ of the RoPE frequency channels and rewrites the channel-allocation rule. 

\noindent\textbf{Depth Channel Reallocation.}
A channel in $\mathcal{I}_z$ has its pretrained signal overwritten by $z_i$. We set two criteria for depth channel reallocation to identify low-cost channels: (i) low frequency, which encodes only long-range global structure~\cite{su2024roformer} and contributes least to local visual discrimination; (ii) weak axis, when a channel is bound to a specific axis of $(t,h,w)$ whose pretrained role for visual tokens is itself weakly informative. The two criteria specialize cleanly to the three RoPE families used by modern VLMs.
Vanilla 1D RoPE: a single linearly-ordered axis, where (ii) is vacuous. We take $\mathcal{I}_z$ as the last $k$ channels (smallest $\theta_j$).
Chunked M-RoPE: channels form three contiguous $T/H/W$ chunks, so we fall back to (i) and take the lowest-frequency channel of each chunk.
Interleaved M-RoPE: the $H,W$ axes saturate before the low-frequency tail, so the tail is purely temporal. For a single image $t$ is constant and carries no signal, so this pure-T tail satisfies both criteria and leaves $H,W$ entirely untouched. The reallocation strategies are visualized in Fig.~\ref{fig:architecture} (b).

\noindent\textbf{The DoPE Operator.}
Every Despa decoder block replaces $f_{rope}(\cdot;\mathbf{p})$ in Eq.~(\ref{eq:attn_master}) with $f'_{rope}(\cdot;\mathbf{p}, \mathbf{z})$, where $\mathbf{z} = (z_1, \dots, z_N)$ collects the scalar depth coordinates supplied to DoPE. 
With channel $\mathcal{I}_z$ fixed as above, DoPE replaces the per-channel rotation by
\begin{equation}
\label{eq:dope_channel}
    \mathbf{r}'^{(j)}_{i} =
        \mathbf{r}^{(j)}_{\tilde{z}_i}     \text{if } i \in \mathcal{V} \;\text{and}\; j \in \mathcal{I}_z, \quad\text{else}\ \ 
        \mathbf{r}^{(j)}_{p^{(j)}_i}.
\end{equation}
$\tilde{z}^{(j)}_i = \ln z_i$. The
rotation frequencies for $\mathcal{I}_z$ are geometrically spaced over
$[2\pi/10,\, 2\pi]$. Text tokens ($i \notin \mathcal{V}$) and channels outside $\mathcal{I}_z$ pass through the original RoPE unchanged, so the pretrained $(t,h,w)$ priors survive on the dominant majority of the spectrum. 

\section{Data Construction for Precise Metric Spatial Reasoning}

\begin{figure*}[t]
    \centering
    \includegraphics[width=\linewidth]{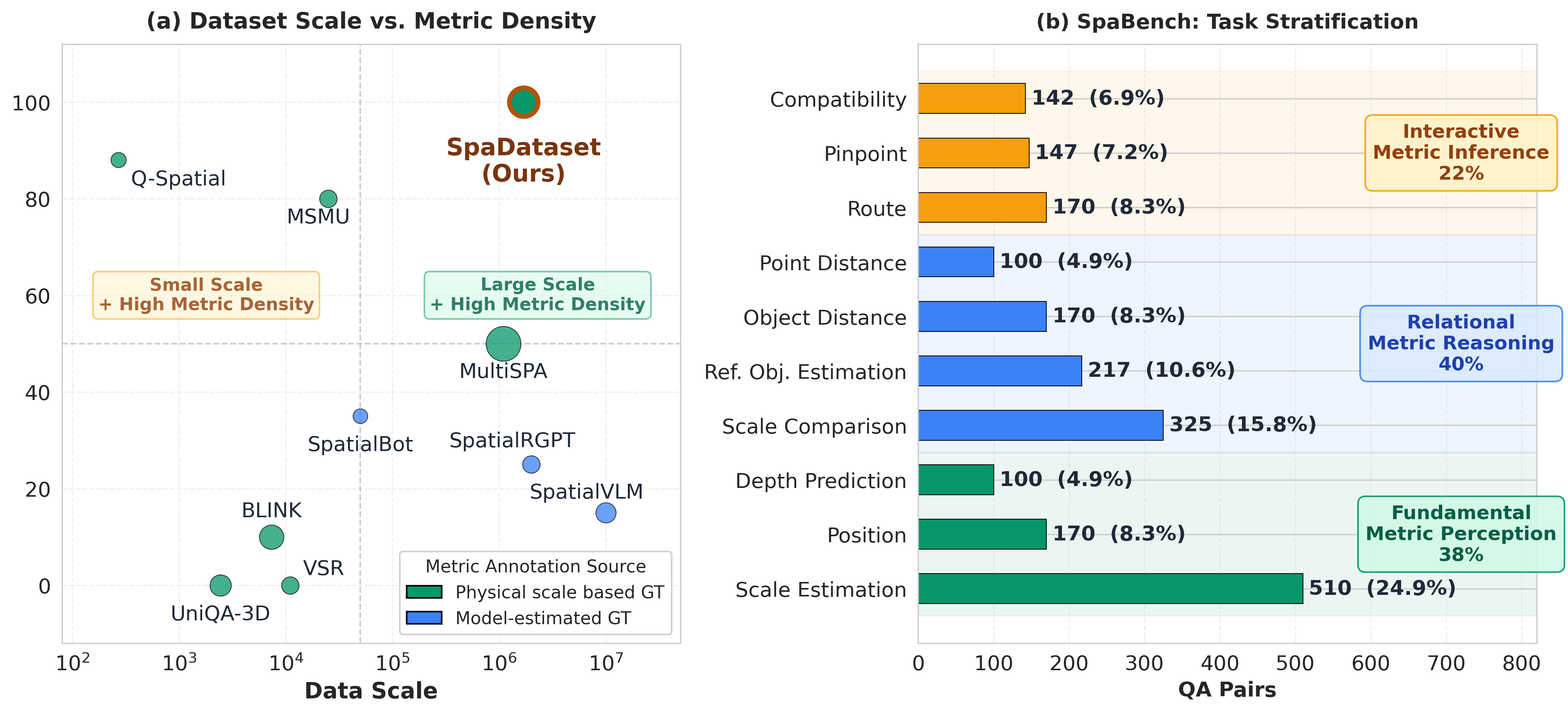}
    \caption{(a) Comparison of various spatial datasets; (b) distribution of tasks in SpaBench across ten fine-grained subcategories, grouped by the three functional tiers.}
    \label{fig:data_distribution}
\end{figure*}

\label{sec:task_categories}

Existing spatial reasoning datasets primarily focus on qualitative spatial reasoning tasks, which can often be solved using semantic information alone, without relying on visual cues. To address this limitation, we propose a more challenging spatial dataset, aiming to evaluate quantitative spatial abilities, which demand a higher level of spatial reasoning and remain largely underexplored.
We propose metric density to measure metric-related spatial annotations per interaction. As shown in Fig.~\ref{fig:data_distribution}(a), existing datasets polarize: small-scale benchmarks (e.g., Q-Spatial\cite{qspatial}) offer high metric density but low volume, while large-scale ones (e.g., SpatialVLM\cite{spatialvlm}, SpatialRGPT\cite{cheng2024spatialrgpt}) focus on qualitative tasks. Our SpaDataset and SpaBench fill this gap, uniquely occupying the upper-right quadrant, achieving both large scale and high metric density.

\noindent\textbf{Data Sources and Composition.}
To ensure broad domain coverage and robust generalization, we extract images and physical property annotations from five heterogeneous sources spanning indoor, outdoor, synthetic, and real-world scenes: Hypersim~\cite{hyperism}, nuScenes~\cite{caesar2020nuscenes}
, Objectron~\cite{objectron2021}, and LingBot-Depth~\cite{lingbot}. Per-source descriptions are provided in Appendix~\ref{app:data_sources}.

SpaDataset focuses on quantitative metric spatial reasoning with physical numerical outputs. We organize metric-related tasks into three functional tiers: \textit{Fundamental Metric Perception}, \textit{Relational Metric Reasoning}, and \textit{Interactive Metric Inference}, which are further decomposed into ten fine-grained sub-categories visualized as the SpaBench distribution in Fig.~\ref{fig:data_distribution}(b). Per-category definitions are provided in Appendix~\ref{app:task_taxonomy}.

\noindent\textbf{Data Generation.}
Our data generation pipeline proceeds in three stages: (i) extracting and unifying 3D bounding boxes from heterogeneous source formats into a common 3D camera coordinate system, together with a curated cross-source semantic vocabulary; (ii) filtering out objects whose 2D projections are heavily occluded ($\geq 50\%$) so that the remaining instances provide sufficient visual evidence for metric reasoning; and (iii) instantiating a rich set of task-specific templates with dynamic placeholders for object labels, spatial relations, and metric values. Implementation details of each stage are provided in Appendix~\ref{app:data_generation}, and the full QA template pool is listed in Appendix~\ref{app:qa_templates}.

\noindent\textbf{Metric Density.}
Unlike existing datasets that typically query a single spatial property per question, our templates are designed so that one QA pair often supervises multiple physical dimensions at once (e.g., predicting an object's length, width, and height jointly under a single \textit{Scale Estimation} prompt), yielding dense quantitative supervision across the dataset.

\noindent\textbf{SpaDataset Statistics.}
SpaDataset contains 1.7M QA pairs, and the total number of physical metric annotations is 5M, ensuring that models are trained on dense, fine-grained quantitative supervision.

\begin{table}[t]
    \centering
    \caption{Results on SpaBench.}

    \label{tab:spabench}
    \resizebox{\textwidth}{!}{\rowcolors{2}{white}{rowgray}
        \begin{tabular}{l|cccccccccc|c}
            \toprule
            \textbf{Model Name} & 
            \textbf{\makecell{Scale\\Est.}} & 
            \textbf{\makecell{Ref. Obj.\\Est.}} & 
            \textbf{\makecell{Abs.\\Dist.}} & 
            \textbf{Pinpoint} & 
            \textbf{\makecell{Scale\\Comp.}} & 
            \textbf{\makecell{Position\\Point}} & 
            \textbf{Compat.} & 
            \textbf{Route} & 
            \textbf{\makecell{Point\\Depth}} & 
            \textbf{\makecell{Point\\Dist.}} & 
            \textbf{Average} \\
            \midrule
            Gemini-3-Pro-Preview & 18.2 & 26.7 & 10.6 & 2.7 & 73.5 & 30.0 & 66.2 & 15.3 & 21.0 & 24.0 & 28.8 \\
            GPT-5.2 & 23.7 & 24.4 & 11.2 & 6.8 & 78.1 & \textbf{51.8} & 68.3 & 9.4 & 17.0 & 16.0 & 30.7 \\
            \midrule
            InternVL3.5-241B-A28B & 23.3 & 17.5 & 11.2 & 19.1 & 70.8 & 34.1 & 63.4 & 17.1 & 17.0 & 14.0 & 28.7 \\
            InternVL3.5-8B & 18.0 & 14.3 & 15.3 & 26.5 & 67.4 & 32.9 & 62.0 & 20.6 & 18.0 & 12.0 & 28.7 \\
            Qwen3.6-Plus & 30.2 & 41.5 & 17.6 & 0.7 & 76.0 & 33.5 & 70.4 & 8.8 & 21.0 & 23.0 & 32.3 \\
            Qwen3-VL-235B-A22B & 30.4 & 45.6 & 18.2 & 1.4 & 74.5 & 32.4 & 69.7 & \underline{22.4} & 29.0 & 15.0 & 33.9 \\
            Qwen3-VL-8B & 27.6 & 26.3 & 24.7 & 0.0 & 69.9 & 27.1 & 69.0 & 8.2 & 22.0 & 13.0 & 28.8 \\
            Qwen3-VL-4B & 27.6 & 12.9 & 18.2 & 0.0 & 69.5 & 30.0 & 67.6 & 14.7 & 8.0 & 10.0 & 25.9 \\
            \midrule
            SD-VLM & 36.2 & 34.9 & 20.1 & 3.5 & 65.5 & 14.5 & 21.1 & 4.7 & 0.0 & 3.7 & 20.4 \\
            Cambrian-S & 15.3 & 15.2 & 8.8 & 0.0 & 63.7 & 29.4 & 50.0 & 5.3 & 15.0 & 3.0 & 20.6 \\
            HY-Embodied-0.5 & 22.8 & 19.8 & 14.1 & 5.9 & 68.3 & 37.6 & 53.5 & 16.5 & 15.0 & 13.0 & 26.6 \\
            SenseNova-SI-1.1-Qwen3-VL-8B & 29.4 & 20.3 & 12.4 & 2.0 & 69.5 & 29.4 & 62.7 & 10.0 & 13.0 & 9.0 & 25.8 \\
            \midrule
            Direct SFT (Qwen3-VL-4B) & \underline{71.6} & \underline{61.8} & \underline{42.9} & \underline{36.1} & \underline{81.5} & 47.1 & \underline{74.7} & 18.8 & \underline{63.0} & \underline{64.0} & \underline{56.1} \\
            \rowcolor{bestcolor!15}
            Despa-4B & \textbf{74.3} & \textbf{62.2} & \textbf{47.6} & \textbf{38.8} & \textbf{83.1} & \underline{47.6} & \textbf{76.1} & \textbf{42.9} & \textbf{70.0} & \textbf{75.0} & \textbf{61.8} \\
            \bottomrule
        \end{tabular}
    }
\end{table}
\textbf{SpaBench Statistics.}
We propose SpaBench, which contains 2,051 QA pairs with physical metric annotations and is the only benchmark that covers all ten fine-grained metric sub-categories of SpaDataset (full per-benchmark comparison shown in Appendix~\ref{app:benchmark_comparison}). As shown in Fig.~\ref{fig:data_distribution}(b), the benchmark achieves balanced stratification across three functional tiers, enabling fine-grained diagnosis of model capabilities from basic metric perception to complex spatial reasoning. For evaluation, LLMs extract the predicted numerical value. A prediction is considered correct if it lies within a predefined threshold of the ground-truth metric.

\section{Experiments}
\label{sec:experiments}

\noindent\textbf{Models and Training.} 
We instantiate Despa on Qwen3-VL-4B-Instruct as the default backbone and apply it to LLaVA-1.5-7B (1D RoPE), Qwen2.5-VL-7B (chunked M-RoPE), and Qwen3-VL-8B (interleaved M-RoPE) to cover all RoPE variants. Per-token depth and world coordinates required by GPE are precomputed offline. All parameters are fine-tuned on A100 GPUs (24 GPU hours for the 4B model), with per-GPU batch size 1 and a learning rate decayed from $1\mathrm{e}{-5}$ to $1\mathrm{e}{-6}$. 
We utilize Depth Anything 3 (DA3)~\cite{lin2025depth} as an offline depth estimator, obtaining the metric depth for each frame in a single forward pass per input video.

\noindent\textbf{Baseline.} We compare with (i) proprietary VLMs Gemini-3-Pro-Preview~\cite{team2023gemini} and GPT-5.2~\cite{gpt4}, (ii) open-source generalists from the Qwen3-VL~\cite{bai2025qwen3vltechnicalreport} and InternVL3.5~\cite{wang2025internvl3_5} families, and (iii) spatial specialists including SD-VLM~\cite{chen2025sdvlm}, Cambrian-S~\cite{yang2025cambrians}, HY-Embodied-0.5~\cite{tencent2026hyembodied05}, SenseNova-SI-1.1~\cite{sensenova-si}, and RoboRefer~\cite{zhou2025roborefer}. To isolate the contribution of GPE/DoPE from training data, we also report Direct SFT: fine-tuning the Qwen3-VL-4B backbone on each benchmark’s training set using standard interfaces of Eq.~(\ref{eq:attn_master}) without depth injection or rotary modulation.

\subsection{Results on SpaBench}

\begin{table*}[t]
    \centering
    \begin{minipage}[t]{0.52\textwidth}
        \centering
        \caption{Generalization across spatial datasets. }
        
        \resizebox{\linewidth}{!}{ 
            \rowcolors{2}{white}{rowgray}
            \begin{tabular}{l|ccc}
                \toprule
                \textbf{Model Name} & \textbf{MSMU} & \textbf{RefSpatial-U} & \textbf{VSI-Bench} \\
                \midrule
                Gemini-3-Pro-Preview  & 43.4 & \textbf{45.3} & 52.5 \\
                GPT-5.2  & 34.9 & 10.8 & 54.5 \\
                \midrule
                InternVL3.5-241B-A28B  & 34.1 & 11.7 & \textbf{69.5} \\
                InternVL3.5-8B  & 34.7 & 3.0 & 56.1 \\
                Qwen3-VL-235B-A22B  & 43.9 & 11.7 & 62.7 \\
                Qwen3-VL-8B  & 43.3 & 23.4 & 57.9 \\
                \midrule
                SD-VLM-7B & 56.3 & - & - \\
                RoboRefer8B-SFT & - & 37.7 & - \\
                Cambrian-S-7B & - & - & 62.9 \\
                \midrule
                Direct SFT (Qwen3-VL-4B)  & \underline{62.6} & 31.2 & 62.4 \\
                \rowcolor{bestcolor!15}
                Despa-4B & \textbf{66.3} & \underline{42.4} & \underline{66.0} \\
                \bottomrule
            \end{tabular}
        }
        \label{tab:otherbench}
    \end{minipage}\hfill
    \begin{minipage}[t]{0.45\textwidth}
        \centering
        \caption{Performance across architectures and scales.}
        
        \label{tab:othermodel}
        \resizebox{\linewidth}{!}{
            \rowcolors{2}{white}{rowgray}
            \begin{tabular}{l|cc}
                \toprule
                \textbf{Method} & \textbf{SpaBench} & \textbf{VSI-Bench} \\
                \midrule
                Direct SFT (LLaVA-1.5-7B) & 33.2 & - \\
                Despa (LLaVA-1.5-7B) & 35.5 (+2.3) & - \\
                \midrule
                Direct SFT (Qwen2.5-VL-7B) & 51.7 & 52.9 \\
                Despa (Qwen2.5-VL-7B) & 53.6 (+1.9) & 54.7 (+1.8) \\
                \midrule
                Direct SFT (Qwen3-VL-8B) & 54.9 & 61.5 \\
                Despa (Qwen3-VL-8B) & \underline{57.9 (+3.0)} & \underline{64.3 (+2.8)} \\
                \midrule
                Direct SFT (Qwen3-VL-4B) & 56.1 & 62.4 \\
                \rowcolor{bestcolor!15}
                Despa (Qwen3-VL-4B) & \textbf{61.8 (+5.7)} & \textbf{66.0 (+3.6)} \\
                \bottomrule
            \end{tabular}
        }
    \end{minipage}
\end{table*}

\begin{table}[t]
    \centering
    \begin{minipage}[t]{0.53\linewidth}
        \centering
        \caption{Transfer to other spatial benchmarks.}
        \label{tab:general_bench}
        \resizebox{\linewidth}{!}{
            \rowcolors{2}{white}{rowgray}
            \begin{tabular}{l|ccc}
                \toprule
                \textbf{Model Name} & \textbf{\makecell{MMSI\\Bench}} & \textbf{\makecell{MindCube\\Tiny}} & \textbf{\makecell{Omni\\Spatial}} \\
                \midrule
                Gemini-3-Pro-Preview & \textbf{45.2} & 70.9 & \textbf{69.1} \\
                GPT-5.2 & \underline{41.3} & 60.4 & \underline{57.4} \\
                \midrule
                InternVL3.5-8B & 29.0 & 40.2 & 47.4 \\
                Qwen3-VL-8B & 31.1 & 29.4 & 47.0 \\
                \midrule
                Cambrian-S-7B & 27.1 & 37.9 & 41.9 \\
                SenseNova-SI-1.1-Qwen3-VL-8B & 38.1 & \textbf{73.8} & 43.0 \\
                \midrule
                \rowcolor{bestcolor!15}
                Despa-4B & 38.4 & \underline{73.6} & 43.1 \\
                \bottomrule
            \end{tabular}
        }
    \end{minipage}
    \hfill
    \begin{minipage}[t]{0.44\linewidth}
        \centering
        \caption{Ablation study.}
        \label{tab:spabench_ablation}
        \resizebox{\linewidth}{!}{
            \rowcolors{2}{white}{rowgray}
            \begin{tabular}{ccc|cc}
                \toprule
                \textbf{Dataset} & \textbf{GPE} & \textbf{DoPE} & \textbf{SpaBench} & \textbf{VSI-Bench} \\
                \midrule
                \xmark & \xmark & \xmark & 24.3 & 52.6 \\
                \cmark & \xmark & \xmark & 56.1 & 62.4 \\
                \cmark & \cmark & \xmark & 58.4 & \underline{64.9} \\
                \cmark & \xmark & \cmark & \underline{58.8} & 63.9 \\
                \rowcolor{bestcolor!15}
                \cmark & \cmark & \cmark & \textbf{61.8} & \textbf{66.0} \\
                \bottomrule
            \end{tabular}
        }
    \end{minipage}
\end{table}

\noindent\textbf{Despa establishes a new state of the art with a 4B backbone.} Table~\ref{tab:spabench} reports per-task accuracies on the ten metric categories of SpaBench. Despa reaches an average of 61.8\%, surpassing the best open-source generalist Qwen3-VL-235B-A22B (33.9\%) by 27.9 points and the strongest closed-source model GPT-5.2 (30.7\%) by 31.1 points despite using $\sim$60$\times$ fewer parameters. Spatial specialists such as SD-VLM (20.4\%) and SenseNova-SI-1.1 (25.8\%), which inject 2D spatial supervision but leave the token and rotary interfaces untouched, also fall far below. The gap is therefore not closed by either parameter scaling or task-specific fine-tuning, supporting our claim in Sec.~\ref{sec:analysis} that the bottleneck is structural rather than a matter of capacity.

\noindent\textbf{Gains over Direct SFT concentrate on metric- and depth-sensitive tasks.} Sharing identical training data and backbone, Despa improves the average by 5.7 points, but with a strongly task-dependent pattern. The largest gains appear precisely where reasoning depends on out-of-plane geometry: Route +24.1, Point Distance +11.0, Point Depth +7.0, and Absolute Distance +4.7, tasks on which every other baseline collapses to single digits. In contrast, tasks largely solvable from 2D layout (Reference Object, Position Point, Scale Comparison, Compatibility) show only modest gains ($\le$1.6), since Direct SFT already saturates these from planar cues. This decomposition matches our analysis: GPE attaches an explicit metric anchor to mitigate token-side collapse (Insight~1), while DoPE encodes $\Delta z$ in the rotary spectrum to restore depth-aware attention (Insight~2). Pinpoint additionally illustrates that off-the-shelf generalists score near chance ($\le$6.8) regardless of scale, and Despa adds another +2.7 over Direct SFT, showing that GPE/DoPE is complementary to data-side supervision rather than a substitute.

\noindent\textbf{Comparison to methods using geometry-oriented vision encoders.} We further train two representative approaches, Spatial-MLLM~\cite{wu2025spatialmllm} and VG-LLM~\cite{zheng2026learning}, which augment VLMs with geometry-oriented vision encoders (VGGT~\cite{wang2025vggt}), on the same SpaDataset. They reach only 49.5\% and 50.8\%, respectively, below Despa 61.8\%. 

\subsection{Generalization Analysis}

\textbf{Generalization on Different Datasets.} To verify that Despa generalizes across spatial training distributions rather than being tied to SpaDataset, we fine-tune the same Qwen3-VL-4B backbone separately on three datasets and evaluate on their matching benchmarks.
The results are shown in Table~\ref{tab:otherbench}. On MSMU \cite{chen2025sdvlm}, Despa-4B reaches 66.3\%, surpassing general-purpose baselines like Qwen3-VL-235B (43.9\%) and Gemini-3-Pro-Preview (43.4\%), as well as the spatial specialist SD-VLM-7B (56.3\%). On RefSpatial-U \cite{zhou2025roborefer}, Direct SFT reaches only 31.2\% while Despa attains 42.4\%, exceeding RoboRefer8B-SFT (37.7\%) and trailing only Gemini-3-Pro-Preview (45.3\%). On multi-frame VSI-Bench \cite{yang2024vsibench}, Despa reaches 66.0\%, outperforming Cambrian-S-7B (62.9\%) and Qwen3-VL-235B (62.7\%), trailing only InternVL3.5-241B (69.5\%). The results confirm that the dual-loci correction of GPE/DoPE can lift every spatial training distribution we tried, including the multi-frame regime.

\textbf{Generalization on Different Architectures.}
To verify Despa as a generic design, we instantiate it on three RoPE-based architectures: LLaVA-1.5-7B (1D RoPE), Qwen2.5-VL-7B (chunked M-RoPE), and Qwen3-VL-4B/8B (interleaved M-RoPE). Table~\ref{tab:othermodel} shows consistent gains across four backbones (+2.3, +1.9, +3.0, +5.7 on SpaBench; +1.8, +2.8, +3.6 on VSI-Bench), confirming compatibility with any pretrained frequency layout. The largest gain is on the smallest backbone: Despa-4B outperforms its 8B counterpart (61.8 vs. 57.9) despite similar Direct SFT baselines (54.9 vs. 56.1). This supports Insight~1: larger backbones have stronger semantic priors that compress metric quantities, reducing plasticity for GPE, confirming spatial collapse is architectural, not capacity-limited.

\subsection{Transfer to Other Spatial Benchmarks}

We evaluate Despa-4B trained with SpaDataset and other general spatial datasets including SenseNova-SI\cite{sensenova-si} in a transfer setting on three other spatial benchmarks: MMSI-Bench (multi-image), MindCube-Tiny (viewpoint/mental rotation), and OmniSpatial (broad QA). Table~\ref{tab:general_bench} shows that Despa-4B remains competitive. On MindCube-Tiny, it achieves 73.6, matching the 8B specialist SenseNova-SI-1.1 (73.8) and outperforming closed-source models like Gemini-3-Pro-Preview (70.9).
On MMSI-Bench, Despa-4B (38.4) surpasses Qwen3-VL-8B (31.1) and InternVL3.5-8B (29.0), matching the 8B SenseNova specialist (38.1) at half the parameters. On OmniSpatial, Despa-4B (43.1) edges past SenseNova (43.0) and Cambrian-S-7B (41.9), but trails large generalists and closed-source models.
The dual-locus correction lifts a 4B model to the level of 8B spatial specialists on these benchmarks, with the residual gap concentrated on qualitative reasoning rather than metric or viewpoint understanding.

\begin{table}[t]
    \centering
    \begin{minipage}[t]{0.4\linewidth}
        \centering
        \caption{Channel reallocation of DoPE.}
        
        \label{tab:strategies}
        \resizebox{\linewidth}{!}{
            \rowcolors{2}{white}{rowgray}
            \begin{tabular}{l|cc}
                \toprule
                \textbf{Strategy} & \textbf{SpaBench} & \textbf{VSI-Bench} \\
                \midrule
                Full Channel & 57.7 & 57.5 \\
                DoPE on $(h,w)$ & \underline{59.6} & 60.8 \\
                Interleaved & 56.7 & \underline{64.6} \\
                \rowcolor{bestcolor!15}
                Tail Channels & \textbf{61.8} & \textbf{66.0} \\
                \bottomrule
            \end{tabular}
        }
    \end{minipage}
    \hfill
    \begin{minipage}[t]{0.5\linewidth}
        \centering
        \caption{Robustness analysis of depth noise.}
        
        \label{tab:depth_noise}
        \resizebox{\linewidth}{!}{
            \rowcolors{2}{white}{rowgray}
            \begin{tabular}{l|ccccc}
                \toprule
                \textbf{Noise Level} & \textbf{0} & \textbf{0.05} & \textbf{0.1} & \textbf{0.5} & \textbf{no depth} \\
                \midrule
                \rowcolor{bestcolor!15}
                \textbf{SpaBench} & \textbf{61.8} & \underline{61.7} & 60.3 & 58.9 & 56.1 \\
                \bottomrule
            \end{tabular}
        }
    \end{minipage}
\end{table}

\subsection{Ablation Study and Analysis}
\noindent\textbf{Component Ablation: GPE and DoPE.}
The factorial ablation in Table~\ref{tab:spabench_ablation} disentangles GPE and DoPE. On top of Direct SFT (56.1 / 62.4), GPE alone yields +2.3 / +2.5, and DoPE alone yields +2.7 / +1.5. GPE benefits multi-frame tasks (VSI-Bench) requiring world-coordinate consistency, while DoPE excels on metric-dense single-image tasks (SpaBench). Combining both pushes performance to 61.8 / 66.0 (+5.7 / +3.6). The super-additivity on SpaBench confirms the dual-loci design: GPE alone enriches content but keeps attention 2D; DoPE alone enables 3D attention but on entangled tokens. Only together do GPE's depth anchors reach the right neighbors via DoPE's depth-aware attention.

\noindent\textbf{WPE Design for Multi-view Consistency.}
DPE and WPE are the two instances of GPE, differing only in whether the anchor lives in the camera frame or in a shared world frame. On VSI-Bench, replacing WPE with DPE,  WPE reaches 66.0\% versus 63.0\% for DPE, a 3.0-point gap that quantifies the cost of view-dependent anchors. 
By lifting depth into a frame-shared anchor via Eq.~(\ref{eq:world_lift}), WPE enforces multi-view consistency at the input rather than leaving it as a learning burden on attention.

\noindent\textbf{DoPE Channel Allocation.}
Table~\ref{tab:strategies} stress-tests the two design criteria for $\mathcal{I}_z$ in Sec.~\ref{sec:method_dope}: a channel is a low-cost reallocation target only when it (i) lies at the low-frequency end of $\mathcal{I}$ and (ii) is bound to an axis whose pretrained role is weakly informative for visual tokens. Full Channel (replacing all channels with depth) violates both and yields the worst score (57.7 / 57.5). Interleaved (round-robin subset) violates only (i) and collapses on SpaBench (56.7) where pixel-level cues matter. DoPE on $(h,w)$ respects (i) but violates (ii), stalling at 59.6 / 60.8. Our default Tail Channels strategy 
is the only one to satisfy both criteria, reaching the best 61.8 / 66.0.

\noindent\textbf{Robustness to Depth Noise.}
Table~\ref{tab:depth_noise} probes whether degraded depth from a weaker estimator would erase Despa's gains by injecting multiplicative Gaussian noise of relative scale $\{0, 0.05, 0.1, 0.5\}$ at inference time. Performance degrades smoothly: 5\% noise causes a 0.1-point drop, 10\% causes 1.5 points, and even 50\% (far beyond typical monocular errors) retains 58.9, still 2.8 points above Direct SFT. In the case of no depth (anchor set to a constant), Despa recovers exactly the 56.1 of Direct SFT, indicating that GPE/DoPE introduces no penalty when its input is uninformative.
Despa can therefore be deployed with off-the-shelf depth estimators rather than requiring depth ground truth.

\begin{table}[t]
    \centering
    \begin{minipage}[t]{0.48\linewidth}
        \centering
        \caption{Depth probes on visual tokens.}
        \label{tab:token_probe}
        \resizebox{\linewidth}{!}{
            \rowcolors{2}{white}{rowgray}
            \begin{tabular}{l|ccc}
                \toprule
                \textbf{Input} & \textbf{Spearman}$\uparrow$ & \textbf{AbsRel}$\downarrow$ & $\boldsymbol{\delta{<}1.25}$$\uparrow$ \\
                \midrule
                Visual tokens & 0.597 & 0.303 & 0.585 \\
                \rowcolor{bestcolor!15}
                + GPE & \textbf{0.936} & \textbf{0.074} & \textbf{0.947} \\
                \bottomrule
            \end{tabular}
        }
    \end{minipage}
    \hfill
    \begin{minipage}[t]{0.5\linewidth}
        \centering
        \caption{Depth probes on attention weights.}
        \label{tab:attn_probe}
        \resizebox{\linewidth}{!}{
            \rowcolors{2}{white}{rowgray}
            \begin{tabular}{l|ccc}
                \toprule
                \textbf{Setting} & \textbf{Spearman}$\uparrow$ & \textbf{AbsRel}$\downarrow$ & $\boldsymbol{\delta{<}1.25}$$\uparrow$ \\
                \midrule
                Vanilla & 0.528 & 0.328 & 0.560 \\
                GPE only & 0.574 & 0.305 & 0.584 \\
                DoPE only & \underline{0.723} & \underline{0.236} & \underline{0.691} \\
                \rowcolor{bestcolor!15}
                GPE+DoPE & \textbf{0.729} & \textbf{0.229} & \textbf{0.707} \\
                \bottomrule
            \end{tabular}
        }
    \end{minipage}
\end{table}

\subsection{Mechanistic Evidence for Spatial Collapse}
\label{sec:exp_probing}
We conduct two stage-specific diagnostics using ridge probes to predict per-token metric depth, measured by Spearman correlation, AbsRel, and $\delta{<}1.25$. The probes are trained on 10K SpaDataset images and evaluated on a disjoint set of 1K images.

We predict per-token metric depth from the original visual tokens versus the geometry-informed tokens after GPE. Table~\ref{tab:token_probe} shows Spearman increasing from 0.597 to 0.936. GPE directly restores metric-depth information in the token representation, confirming its role against token-side collapse.

We probe depth from answer-to-visual attention weights, concatenating all 36 layers $\times$ 32 heads into a 1152-dim feature per token. As attention depends jointly on GPE and DoPE, Table~\ref{tab:attn_probe} reports their factorial comparison. GPE alone improves Spearman only marginally  whereas adding DoPE yields a much larger gain. Metric-depth structure in attention is thus dominated by the rotary injection, supporting DoPE's role against position-side collapse. 

\section{Conclusion}
In this paper, we identify that VLMs’ metric spatial reasoning deficits stem from spatial collapse, comprising token-side and position-side collapse. To address this, we propose Despa, a lightweight extension that injects metric 3D information via Geometric Positional Embedding (GPE) and Depth-aware Rotational Positional Embedding (DoPE), enabling 3D-aware self-attention with minimal disruption to pretrained knowledge.
We also introduce SpaDataset and SpaBench, the largest dense fine-grained training corpus and benchmark for metric spatial reasoning in VLMs.
Despa consistently outperforms general-purpose, closed-source, and spatial-specialized baselines across multiple benchmarks and RoPE-based architectures, achieving SOTA on a 4B backbone. Our findings underscore spatial collapse as a key bottleneck and point toward robust spatial intelligence in VLMs.

\noindent\textbf{Limitations.} High-quality physical metric annotations remain scarce, and our image GPE still rely on modality-specific anchors rather than a unified geometric interface. In future work, we will unify GPE and further scale up metric data to push the limits of spatial intelligence.

\section*{Acknowledgments}
This work was supported by Alibaba Postdoc Program. We would like to thank the Qwen Team at Alibaba Token Hub (ATH), Alibaba Group, for providing the computational resources and foundation models (Qwen) used in this research.

\bibliography{ref}
\bibliographystyle{unsrt}

\newpage

\appendix

\newpage
\thispagestyle{empty}

\appendix
\begin{center}
    \LARGE\textbf{Despa: Resolving Spatial Collapse in VLMs via Depth-Grounded Geometry}

    \vspace{0.3cm}
    
    \Large{Appendix}
\end{center}
\begingroup
\hypersetup{
    colorlinks=true,
    linkcolor=blue,
    linkbordercolor=white,
    pdfborder={0 0 0}
}

\startcontents[sections]
\section*{Table of Contents}
\vspace{-15pt}\noindent\hrulefill

\printcontents[sections]{l}{1}{\setcounter{tocdepth}{2}}
\endgroup
\noindent\hrulefill

\newpage

\definecolor{idebg}{HTML}{F0F4F8}

\lstdefinestyle{mystyle}{
    backgroundcolor=\color{idebg},
    frame=none,
    framerule=0pt,
    basicstyle=\fontfamily{pcr}\small,
    breaklines=true,
    keepspaces=true,
    numbers=none,
    showspaces=false,
    showstringspaces=false,
    showtabs=false,
    tabsize=4,
    xleftmargin=0pt,
    xrightmargin=0pt,
    aboveskip=8pt,
    belowskip=8pt,
    lineskip=4pt,
    columns=flexible,
    basewidth=0.5em
}
\lstset{style=mystyle}

\section{SpaDataset Construction Details}
\label{app:dataset}

This appendix complements Section~\ref{sec:task_categories} by providing the implementation details of SpaDataset that are deferred from the main text. We describe (i) the five heterogeneous data sources, (ii) the full task taxonomy with per-category definitions, (iii) the annotation extraction and unification pipeline, (iv) the object filtering criterion, and (v) the QA generation procedure together with the high metric-density design. The full QA template pool used during generation is listed separately in Appendix~\ref{app:qa_templates}.

\subsection{Data Sources}
\label{app:data_sources}

SpaDataset is constructed from five heterogeneous sources that together span indoor, outdoor, synthetic, and real-world domains and provide complementary forms of physical ground truth:
\begin{itemize}
    \item \textbf{Hypersim}~\cite{hyperism}: photorealistic synthetic indoor scenes rendered from artist-built 3D meshes. The mesh-derived ground truth allows millimeter-level annotation accuracy and is free of sensor noise.
    \item \textbf{nuScenes}~\cite{caesar2020nuscenes}: real-world outdoor autonomous-driving scenarios with 3D bounding boxes calibrated to LiDAR returns, providing reliable metric depth at long range and outdoors.
    \item \textbf{Objectron}~\cite{objectron2021}: real-world object-centric videos with consistent-scale 3D bounding boxes around everyday objects, useful for fine-grained per-object metric estimation.
    \item \textbf{LingBot-Depth}~\cite{lingbot}: large-scale RGB-D captures from diverse indoor and outdoor scenes that primarily supply dense depth supervision rather than object-level boxes.
\end{itemize}
This combination intentionally crosses two axes, indoor/outdoor and synthetic/real, so that models trained on SpaDataset are exposed to both clean ground truth and noisy in-the-wild geometry within a single training distribution.

\subsection{Task Taxonomy}
\label{app:task_taxonomy}

We decompose metric spatial reasoning into three functional tiers, which together comprise ten fine-grained sub-categories. The grouping reflects the cognitive load of each task, from single-object property recognition to multi-object reasoning to action-oriented inference. The same taxonomy is used as the column structure of Table~\ref{tab:metric_task_comparison} and as the proportion stratification in Fig.~\ref{fig:data_distribution}(b).

\textbf{Fundamental Metric Perception.} Single-object physical-property recognition that does not require cross-object comparison.
\begin{itemize}
    \item \textit{Scale Estimation}: predict an object's metric dimensions (length, width, height).
    \item \textit{Position}: predict the 2D image-plane coordinates of an object, or look up an object given coordinates.
    \item \textit{Depth}: predict the metric depth of a point or an object in the camera frame.
\end{itemize}

\textbf{Relational Metric Reasoning.} Quantification of metric relations between two or more objects.
\begin{itemize}
    \item \textit{Object Distance}: metric distance between two objects.
    \item \textit{Point Distance}: metric distance between two annotated 2D points back-projected to 3D.
    \item \textit{Scale Comparison}: which of multiple objects is taller, lower, larger, or smaller.
    \item \textit{Reference Object Estimation}: estimate one object's dimension given another object's dimension as a metric reference, requiring scale propagation across the scene.
\end{itemize}

\textbf{Interactive Metric Inference.} Action planning and feasibility prediction grounded in precise metric estimation.
\begin{itemize}
    \item \textit{Route}: produce a directional move (front/back, left/right) and metric distance to navigate from one object to another.
    \item \textit{Pinpoint}: produce a 2D point with a specified metric offset relative to an anchor object.
    \item \textit{Compatibility}: decide whether an agent of a given physical width can fit between two objects.
\end{itemize}

\subsection{Details of SpaDataset/SpaBench Generation}
\label{app:data_generation}

\begin{figure*}[t]
    \centering
    \includegraphics[width=\linewidth]{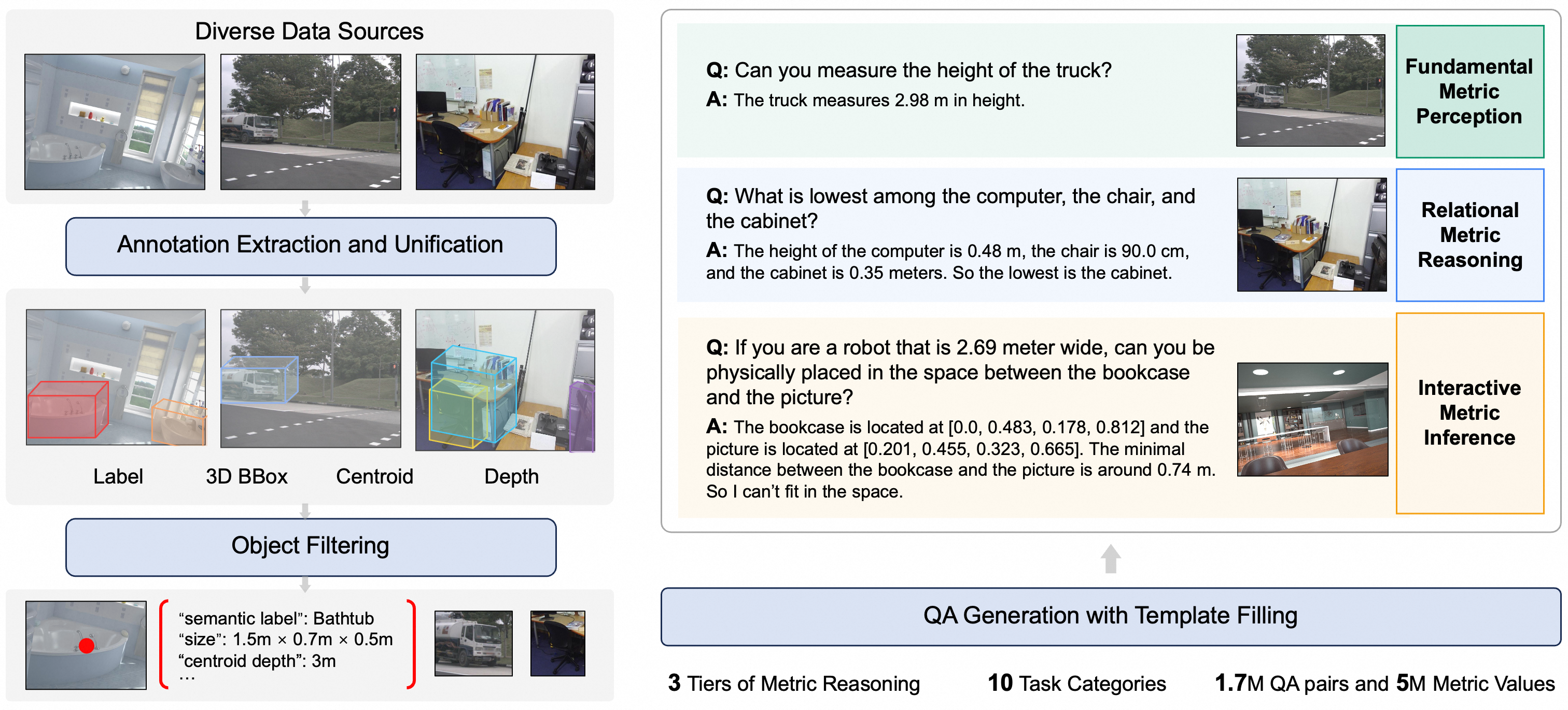}
    \caption{The data generation pipeline of SpaDataset which contains hierarchical and abundant metric reasoning tasks for spatial intelligence.}
    \label{fig:data_generation}
\end{figure*}

A visual illustration of the data generation pipeline is shown in Fig.~\ref{fig:data_generation}.

\textbf{Annotation Extraction and Unification.}
The five sources expose 3D geometry in incompatible formats: Hypersim\cite{hyperism} provides mesh vertices, nuScenes\cite{caesar2020nuscenes} provides LiDAR-derived cuboids
, Objectron\cite{objectron2021} provides per-frame object-centric boxes, and LingBot-Depth\cite{lingbot} provides dense depth maps. We extract from each source a canonical 3D representation comprising the object centroid coordinates and physical dimensions in metric units, expressed in a common 3D camera coordinate system. This step normalizes the box conventions (axis-aligned vs.\ oriented, world frame vs.\ camera frame) and converts every measurement into meters, so that downstream QA generation operates on a single homogeneous annotation interface regardless of source.

We further curate the semantic vocabulary across sources to resolve label inconsistencies: objects annotated with divergent category names (e.g., semantic variations for common household items) are mapped to a unified taxonomy. We then filter and retain only object categories that have a sufficient instance count across the merged dataset, which both ensures statistical reliability for fine-grained evaluation and removes long-tail labels with ambiguous semantics.

\textbf{Object Filtering.}
\label{app:object_filtering}
Even after annotation unification, not all object instances are suitable QA targets. Heavily occluded objects expose only fragmented visual evidence, which makes any metric prediction depend more on prior knowledge than on the input image. Before generating QA pairs, we therefore exclude objects whose projected 2D regions are severely occluded, retaining only instances with less than $50\%$ of their pixels occluded by other objects or scene structures. The threshold is chosen empirically as the point at which the remaining objects still provide sufficient visual evidence for metric reasoning while keeping the dataset size large enough for training. This filter protects the model from learning to hallucinate metric values from cues that do not exist in the visible image.

\textbf{QA Generation.}
\label{app:qa_generation}
For each retained object (or object pair/triple), we instantiate a rich set of task-specific templates that differ both in questioning style (declarative, interrogative, comparative) and in reasoning complexity (single-property vs.\ multi-property answers). Each template carries dynamic placeholders for object labels, spatial relations, and metric values, which are filled in from the unified annotations described above. The full template pool, organized by sub-category, is listed in Appendix~\ref{app:qa_templates}.

\subsection{Metric Density}
A central design choice is to make each QA pair as metric-dense as possible. Unlike existing datasets that typically query a single spatial property per question, our templates often require estimating multiple physical dimensions within a single interaction. For instance, a \textit{Scale Estimation} template may demand complete dimensional prediction:
\begin{quote}
\textit{Q: What is the size of [object A]?\\
A: The size of [object A] is [Length] $\times$ [Width] $\times$ [Height].}
\end{quote}
This single QA pair yields three independent metric values. Aggregated across SpaDataset's 1.7M QA pairs, this design produces nearly 5M physical metric annotations, providing the dense quantitative supervision that we observe in Section~\ref{sec:experiments} to be critical for closing the spatial-collapse gap.

\subsection{Comparison with Existing Spatial Benchmarks}
\label{app:benchmark_comparison}

To position SpaBench against prior work, Table~\ref{tab:metric_task_comparison} compares its task coverage against nine existing spatial reasoning benchmarks across the ten metric sub-categories defined above. \cmark{} indicates full support with precise physical-scale ground truth, while \xmark{} indicates either no support or purely qualitative reasoning without metric values. Two observations follow.

First, \textbf{SpaBench is the only benchmark that supports all ten sub-categories simultaneously}; among prior benchmarks the highest task coverage is five (MSMU\cite{chen2025sdvlm}), and several widely used benchmarks such as BLINK\cite{fu2024blink} and VSR\cite{liu-etal-2023vsr} support none of the ten precise-metric tasks because they are formulated as qualitative spatial reasoning. Second, \textbf{the structural gap is concentrated on the Interactive Metric Inference tier}: none of the nine prior benchmarks supports any of Route, Pinpoint, or Compatibility, all of which require composing precise metric estimation with action-oriented planning. This task-coverage gap mirrors the metric-density gap visualized in Fig.~\ref{fig:data_distribution}(a) and motivates SpaBench as a unified evaluation suite for fine-grained quantitative spatial reasoning.

\begin{table*}[t]
\centering
\footnotesize
\setlength{\tabcolsep}{2pt}
\renewcommand{\arraystretch}{1.25}
\caption{Comparison of metric spatial reasoning tasks across benchmarks. 
\cmark~indicates full support with precise physical-scale GT; 
\xmark~indicates unsupported or purely qualitative reasoning. 
SpaBench is the sole benchmark covering all ten fine-grained metric tasks.}
\label{tab:metric_task_comparison}
\begin{tabular}{
  @{} 
  l
  C{1.0cm}
  C{0.75cm} C{0.75cm} C{0.75cm}
  C{0.75cm} C{0.75cm} C{0.75cm} C{0.75cm}
  C{0.75cm} C{0.75cm} C{0.75cm}
  C{0.9cm}
  @{}
}
\toprule
 & & \multicolumn{3}{c}{\textbf{Fundamental Perception}} & \multicolumn{4}{c}{\textbf{Relational Reasoning}} & \multicolumn{3}{c}{\textbf{Interactive Inference}} & \textbf{Nums} \\
\cmidrule(lr){3-5} \cmidrule(lr){6-9} \cmidrule(lr){10-12}
\textbf{Benchmark} & \textbf{Volume} & 
\makebox[0.75cm][c]{\rotatebox{90}{Scale Est.}} & 
\makebox[0.75cm][c]{\rotatebox{90}{Position}} & 
\makebox[0.75cm][c]{\rotatebox{90}{Depth}} & 
\makebox[0.75cm][c]{\rotatebox{90}{Obj.Dist}} & 
\makebox[0.75cm][c]{\rotatebox{90}{Pt.Dist}} & 
\makebox[0.75cm][c]{\rotatebox{90}{ScaleCmp}} & 
\makebox[0.75cm][c]{\rotatebox{90}{Ref.Obj}} & 
\makebox[0.75cm][c]{\rotatebox{90}{Route}} & 
\makebox[0.75cm][c]{\rotatebox{90}{Pinpoint}} & 
\makebox[0.75cm][c]{\rotatebox{90}{Compat.}} & 
\\
\midrule
MultiSPA  \cite{xu2025multispa}      & 7,800  & \cmark & \cmark & \cmark & \cmark & \xmark & \xmark & \xmark & \xmark & \xmark & \xmark & 4 \\
BLINK   \cite{fu2024blink}        & 3,807  & \xmark & \xmark & \xmark & \xmark & \xmark & \xmark & \xmark & \xmark & \xmark & \xmark & 0 \\
UniQA-3D  \cite{zuo2025uniqa3d}      & 500  & \xmark & \xmark & \cmark & \xmark & \xmark & \xmark & \xmark & \xmark & \xmark & \xmark & 1\\
SpatialVLM  \cite{spatialvlm}    & 546  & \cmark & \xmark & \xmark & \cmark & \xmark & \cmark & \xmark & \xmark & \xmark & \xmark & 3 \\
MSMU  \cite{chen2025sdvlm}          & 987  & \cmark & \cmark & \xmark & \cmark & \xmark & \cmark & \cmark & \xmark & \xmark & \xmark & 5 \\
SpatialRGPT \cite{cheng2024spatialrgpt}    & 1,406  & \cmark & \xmark & \xmark & \cmark & \xmark & \cmark & \xmark & \xmark & \xmark & \xmark & 3 \\
VSR    \cite{liu-etal-2023vsr}         & 2,195  & \xmark & \xmark & \xmark & \xmark & \xmark & \xmark & \xmark & \xmark & \xmark & \xmark & 0 \\
Q-Spatial  \cite{qspatial}     & 271    & \cmark & \xmark & \xmark & \cmark & \xmark & \xmark & \xmark & \xmark & \xmark & \xmark & 2 \\
SpatialBot \cite{cai2024spatialbot}     & 120    & \cmark & \cmark & \cmark & \xmark & \xmark & \xmark & \xmark & \xmark & \xmark & \xmark & 3 \\
\midrule
\textbf{SpaBench (Ours)} & \textbf{2,051} & \cmark & \cmark & \cmark & \cmark & \cmark & \cmark & \cmark & \cmark & \cmark & \cmark & \textbf{10} \\
\bottomrule
\end{tabular}
\end{table*}

\section{QA Templates}
\label{app:qa_templates}
Inspired by MSMU \cite{chen2025sdvlm}, we design and expand spatial QA templates to construct a more comprehensive dataset.
We provide several samples of each category in the Spa Dataset, which are demonstrated as below:

\subsection{Scale Estimation}

\begin{minipage}{\textwidth}
\centering
\begin{lstlisting}[language=Python]
# Scale Estimation
size_template_questions = [ "What is the size of [A]?", "How big is [A]?", "Can you provide the size measurement of [A] ?", ] 
size_template_answers = [ "The size of [A] is [Length] x [Width] x [Height]. ", "[A] is with the length of [Length], width of [Width], and height of [Height]."]

height_template_questions = [ "What is the height of [A]?", "How tall is [A]?", "Can you measure the height of [A] ?", ] 
height_template_answers = [ "The height of [A] is [Height].", "[A] is with the height of [Height].","[A] measures [Height] in height."]

width_template_questions = [ "What is the width of [A]?", "Determine the width of [A].", "Can you measure the width of [A] ?", ] 
width_template_answers = [ "The width  of [A] is [Width].", "[A] is with the width of [Width].","[A] measures [Width] in width."]
\end{lstlisting}
\end{minipage}

\subsection{Position}

\begin{minipage}{\textwidth}
\centering
\begin{lstlisting}[language=Python]
# Position
position1_template_questions = [ "What object is located at ([x],[y])?", "What can you find at ([x],[y])?", "What object does the position ([x],[y]) belong to?", ] 
position1_template_answers = [ "It is [A].", "That is [A].",'[A].']
position2_template_questions = [ "What is the coordinate of [A] ?", ] 
position2_template_answers = [ "([x],[y])." ,"It is located at ([x],[y]) in the image."]
\end{lstlisting}
\end{minipage}

\subsection{Depth Prediction}

\begin{minipage}{\textwidth}
\centering
\begin{lstlisting}[language=Python]
# Grounding
position1_template_questions = [ "What object is located at ([x],[y])?", "What can you find at ([x],[y])?", "What object does the position ([x],[y]) belong to?", ] 
position1_template_answers = [ "It is [A].", "That is [A].",'[A].']
position2_template_questions = [ "What is the coordinate of [A] ?", ] 
position2_template_answers = [ "([x],[y])." ,"It is located at ([x],[y]) in the image."]
\end{lstlisting}
\end{minipage}

\subsection{Object Distance}

\begin{minipage}{\textwidth}
\centering
\begin{lstlisting}[language=Python]
# Object Distance
object_distance_template_questions = [ "What is the distance between [A] and [B]?", "How far away is [A] from [B]?", "Can you provide the distance measurement between [A] and [B]?", ] 
object_distance_template_answers = [ "[A] and [B] are [X] apart.", "A distance of [X] exists between [A] and [B].", "[A] and [B] are [X] apart from each other.","The distance is [X]." ]
\end{lstlisting}
\end{minipage}

\subsection{Point Distance}

\begin{minipage}{\textwidth}
\centering
\begin{lstlisting}[language=Python]
# Marker-based
point1_distance_template_questions = [ "Calculate the distance between the two green points in meters. Output numerical value only."]
point1_distance_template_answers =  ["[X]." ]

# Position-based
point2_distance_template_questions = [ "Compute the spatial physical distances for the following 2 pairs of points [[[x1, y1], [x2, y2]], [[x3, y3], [x4, y4]]]. Output numerical value only."]
point2_distance_template_answers =  ["[Dist1, Dist2]." ]



\end{lstlisting}
\end{minipage}

\subsection{Scale Comparison}

\begin{minipage}{\textwidth}
\centering
\begin{lstlisting}[language=Python]
# Scale Comparison 
taller_template_questions = ["Between [A] and [B], which one is taller/lower?","Which one is taller/lower, [A] or [B]? "]
taller_template_answers = ["The height of [A] is [Height A] and [B] is [Height B], so [X] is taller/lower."]

tallest_template_questions = ["What is tallest/lowest among [A], [B], and [C]?"]
tallest_template_answers = ["The  height of [A] is [Height A], height of [B] is [Height B], and height of [C] is [Height C], so the  tallest is [X]."]

larger_template_questions = ["Between [A] and [B], which one is larger/smaller?","Which one is larger/smaller, [A] or [B]? "]
larger_template_answers = ["The size of [A] is [Length A] x [Width A] x [Height A] and [B] is [Length B] x [Width B] x [Height B], so [X] is larger/smaller."]
\end{lstlisting}
\end{minipage}

\subsection{Reference Object Estimation}

\begin{minipage}{\textwidth}
\centering
\begin{lstlisting}[language=Python]
# two objects
refer1_template_questions = [ "The height of [A] is [Height A], can you measure the height of [B]?"]
refer1_template_answers =  ["Since the height of [A] is [Height A], i think [B] is [Height B] in height.", ]

refer2_template_questions = ["The width of [A] is [Width A], can you measure the width of [B]?"]
refer2_template_answers =  ["Since the width of [A] is [Width A], i think the width of [B] is [Width B]"]

refer3_template_questions = ["The height of [A] is [Height A], can you measure the size of [B]?"]
refer3_template_answers =  ["Since the height of [A] is [Height A], i think the size of [B] is [Length B] x [Width B] x [Height B]."]

# three objects
refer4_three_template_questions=["The height of [A] is [Height A], what is the height of [B] and [C] ?"]
refer4_three_template_answers=["Since the height of [A] is [Height A], i think the height of [B] is [Height B] and the height of [C] is [Height C]."]

refer5_three_template_questions=["The distance between [A] and [B] is [dis A2B], what is the distance between [B] and [C] ?"]
refer5_three_template_answers=["Since the distance between [A] and [B] is [dis A2B], i think the distance between [B] and [C] is [dis B2C]."]
\end{lstlisting}
\end{minipage}

\subsection{Pinpoint}

\begin{minipage}{\textwidth}
\centering
\begin{lstlisting}[language=Python]
# Pinpoint
pinpoint_template_questions = [ "Pinpoint several points above [A].", "Pinpoint several locations above [A].", "Annotate multiple points above [A]."]
pinpoint_template_answers =  ["[A] is located at [bbox1]. The points are ([x1],[y1]), ([x2],[y2])."]



\end{lstlisting}
\end{minipage}

\subsection{Compatibility}

\begin{minipage}{\textwidth}
\centering
\begin{lstlisting}[language=Python]
# Compatibility
compatibility_template_questions = ["If you are a robot that is [X] meter wide, can you fit in the space between [A] and [B]?","If you are a robot that is [X] meter wide, can you be physically placed in the space between [A] and [B]?"]
compatibility_template_answers = ["[A] is located at [bbox1] and [B] is located at [bbox2]. The minimal distance between [A] and [B] is around [dist] m. So I [can/can't] fit in the space."]

\end{lstlisting}
\end{minipage}

\subsection{Route}

\begin{minipage}{\textwidth}
\centering
\begin{lstlisting}[language=Python]
# Route
route_template_questions = ["How to move from [A] to [B]?","Navigate from [A] to [B].","What is the route from [A] to [B]?"]
route_template_answers = ["Move to the [front/back]-[left/right] for [X]."]


\end{lstlisting}
\end{minipage}

\section{Example Results on SpaBench}
\begin{figure*}[!h]
    \centering
    \includegraphics[width=\linewidth]{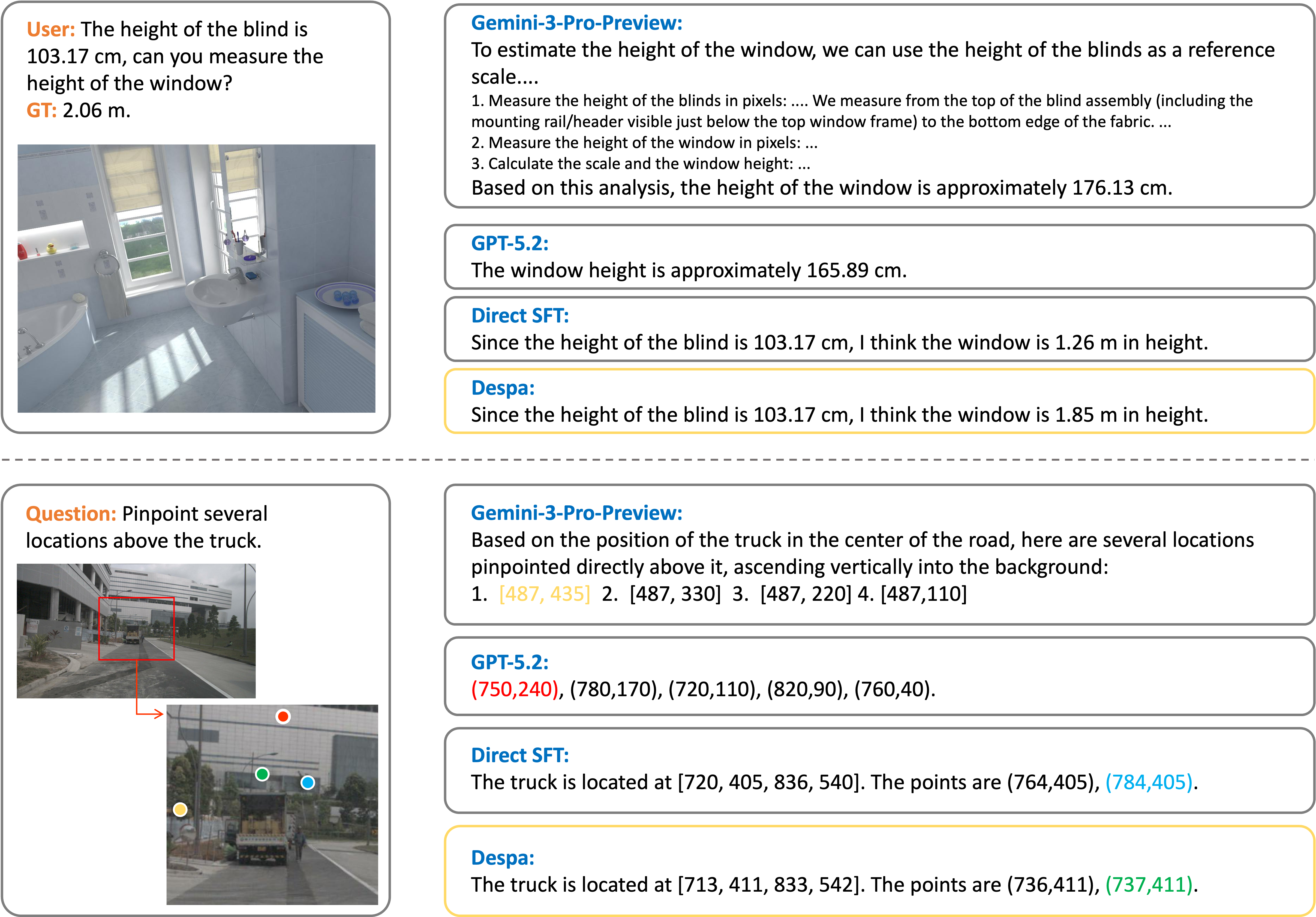}
    \caption{Comparative responses from various models evaluated on SpaBench. Despa demonstrates notable superiority in tasks requiring metric spatial reasoning and precise point-based localization.}
    \label{fig:vis_spabench}
\end{figure*}

Figure \ref{fig:vis_spabench} presents qualitative comparisons between Despa and baseline models (Gemini-3-Pro-Preview\cite{team2023gemini}, GPT-5.2\cite{gpt4}, and Direct SFT) on the SpaBench.  In terms of indoor scene understanding, Despa generates an accurate prediction about the height of the window. Meanwhile, competing models struggle with substantially larger errors. For point-based localization on outdoor scenes, Despa predicts coordinates [787, 411] (highlighted in green) that precisely align with the target, whereas Direct SFT [784, 405] exhibits minor deviation.  It is worth noting that  Gemini-3-Pro-Preview and GPT-5.2 demonstrate substantial localization errors. These results underscore Despa's superior spatial capabilities.

\section{Example Results on RefSpatial}
\begin{figure*}[!h]
    \centering
    \includegraphics[width=0.8\linewidth]{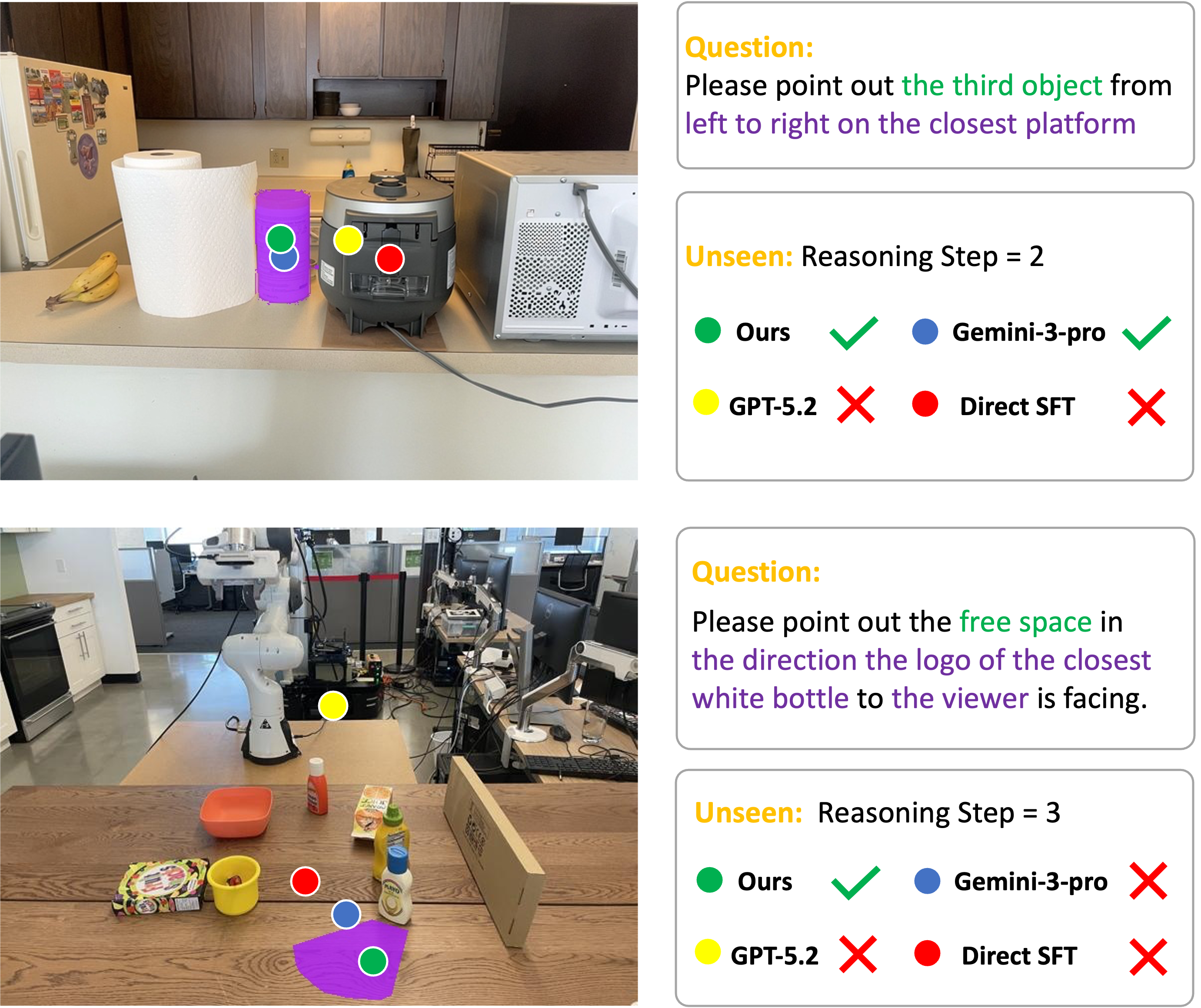}
    \caption{Results of RefSpatial-U Benchmark.Our Despa demonstrates capabilities comparable to Gemini-3-pro.}
    \label{fig:vis_refspatial}
\end{figure*}

Figure \ref{fig:vis_refspatial} shows the results on RefSpatial-U\cite{zhou2025roborefer} tasks combinations across different models. The purple region in the image denotes the target mask. It can be observed that our Despa(highlighted in green) is largely on par with Gemini-3-pro\cite{team2023gemini}(highlighted in blue), significantly surpasses Direct SFT(highlighted in red) and GPT-5.2\cite{gpt4}(highlighted in yellow) on the multi-step reasoning tasks. As evidenced by the visualizations of Despa and Direct SFT, incorporating depth information significantly enhances the model’s understanding of spatial relationships. 

\section{Orther Experiments}
\subsection{Sensitivity to the Choice of Depth Estimator}
We further evaluated sensitivity to the choice of depth estimator. Specifically, we trained Despa using depth maps generated by either DA3~\cite{lin2025depth} or VGGT~\cite{wang2025vggt}, and evaluated both models using depth maps from each estimator:

\begin{table}[h]
    \centering
    \caption{Sensitivity to the choice of depth estimator on SpaBench.}
    \label{tab:depth_estimator}
    \rowcolors{2}{white}{rowgray}
    \begin{tabular}{l|c}
        \toprule
        \textbf{Settings} & \textbf{SpaBench} \\
        \midrule
        No Depth & 56.1 \\
        VGGT-train / VGGT-test & \underline{60.7} \\
        VGGT-train / DA3-test & 60.1 \\
        DA3-train / VGGT-test & 59.7 \\
        \rowcolor{bestcolor!15}
        DA3-train / DA3-test & \textbf{61.8} \\
        \bottomrule
    \end{tabular}
\end{table}

As shown in Table~\ref{tab:depth_estimator}, when the training and test estimators are matched, DA3 and VGGT achieve 61.8 and 60.7, respectively, showing only a modest 1.1 point difference between the two estimators. Changing the estimator at test time causes a 0.6–2.1 point decrease, indicating some sensitivity to the train–test depth distribution. Nevertheless, every estimator configuration remains at least 3.6 points above the no-depth setting.

\subsection{Performance on General Benchmarks}
We conduct additional experiments on four general VL benchmarks, namely MMBench~\cite{liu2024mmbench}, BLINK~\cite{fu2024blink}, MMMU~\cite{yue2024mmmu}, and OCRBench~\cite{liu2024ocrbench}. For fairness, we sample a subset of LLaVA-OneVision-2~\cite{an2026llava} data and mix it into the training set as replay to preserve general capabilities.

\begin{table}[h]
    \centering
    \caption{Performance on standard VL benchmarks.}
    \label{tab:general_vl}
    \rowcolors{2}{white}{rowgray}
    \begin{tabular}{l|cccc}
        \toprule
        \textbf{Model} & \textbf{MMBench} & \textbf{BLINK} & \textbf{MMMU} & \textbf{OCRBench} \\
        \midrule
        Baseline & 83.4 & \textbf{65.6} & \textbf{56.7} & \textbf{875} \\
        Despa & \textbf{85.4} & 64.7 & 55.1 & 853 \\
        \bottomrule
    \end{tabular}
\end{table}

As shown in Table~\ref{tab:general_vl}, Despa exhibits only marginal decreases on BLINK, MMMU, and OCRBench. These results do not show the broad or severe degradation characteristic of catastrophic forgetting.

\end{document}